\pdfoutput=1
\documentclass[conference]{IEEEtran}
\usepackage{times}

\usepackage[numbers]{natbib}
\usepackage{multicol}
\usepackage{booktabs}
\usepackage{graphicx}
\usepackage{xcolor}
\usepackage{pifont}
\usepackage{amsmath,amssymb}
\usepackage{etoolbox}
\usepackage[bookmarks=true,pdfauthor={Chongyang Xu, Zipeng Ye, Yuchen Xie, Ziliang Feng},pdftitle={SParseToBody: Automated Loco-Manipulation Generation via Agentic Sparse Whole-Body Control}]{hyperref}

\definecolor{yesgreen}{HTML}{15803D}
\definecolor{partamber}{HTML}{D97706}
\definecolor{nored}{HTML}{DC2626}
\definecolor{hlred}{HTML}{BE2619}
\definecolor{hlyellow}{HTML}{FFD100}
\definecolor{hlgreen}{HTML}{29E154}
\definecolor{phborder}{HTML}{CBD5E1}
\definecolor{phbg}{HTML}{F8FAFC}
\definecolor{phtext}{HTML}{94A3B8}
\newcommand{\parahead}[1]{\par\vspace{1.5pt}\noindent\textbf{#1.}\ }
\newcommand{\tierhead}[2]{\par\vspace{1.5pt}\noindent\textbf{#2 (#1).}\ }
\newcommand{\beziers}{%
  \raisebox{-0.06em}{\includegraphics[height=0.79em]{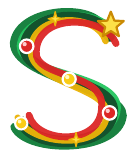}}\nobreak\hspace{0.015em}%
}
\newcommand{\christmasparty}{%
  \raisebox{-0.07em}{\includegraphics[height=0.84em]{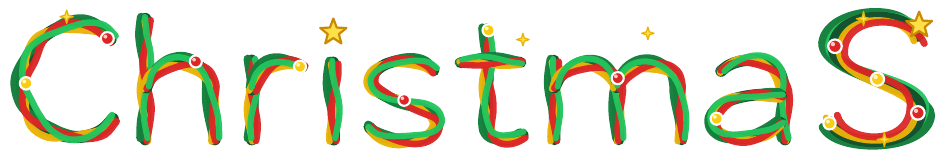}}\textbf{-}\textbf{\textcolor{hlred}{Par}}\textbf{\textcolor{hlyellow}{t}}\textbf{\textcolor{hlgreen}{y}}%
}
\newcommand{\santahato}{%
  o\smash{\makebox[0pt][r]{\raisebox{0.37em}{\includegraphics[height=0.68em]{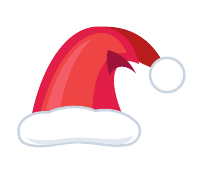}}\hspace{-0.22em}}}%
}

\newcommand{\cmark}{\textcolor{yesgreen}{\ding{51}}}
\newcommand{\pmark}{\textcolor{partamber}{$\triangle$}}
\newcommand{\xmark}{\textcolor{nored}{\ding{55}}}

\makeatletter
\patchcmd{\@maketitle}{\vskip1.0em\par}{\vskip0.25em\par}{}{}
\apptocmd{\@maketitle}{%
  \vspace{-3pt}%
  \begin{center}%
    \sbox0{\includegraphics[width=1.0\textwidth]{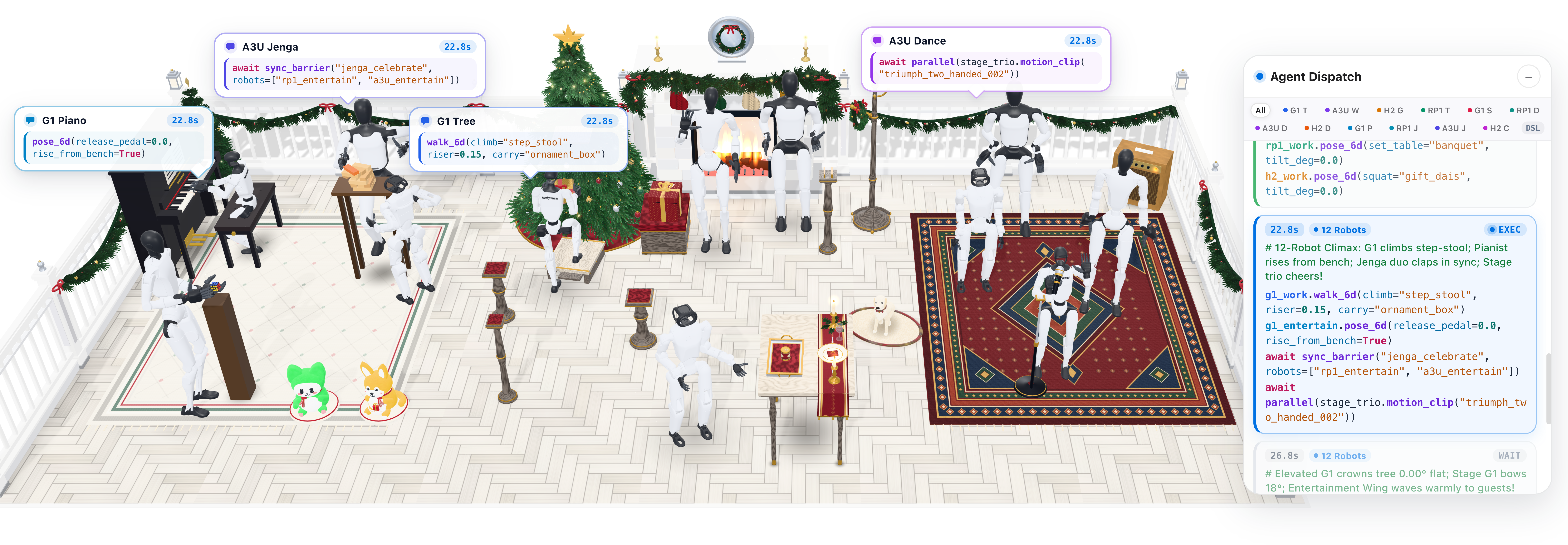}}%
    \noindent\makebox[\textwidth][c]{%
      \usebox0%
      \makebox[0pt][r]{%
        \makebox[\wd0][c]{%
          \raisebox{\dimexpr\ht0+1.5pt\relax}[0pt][0pt]{%
            {\footnotesize $^{\dagger}$Project leader.\quad $^{\text{\scriptsize\ding{41}}}$Corresponding author.\quad $^{*}$Work done during an internship at LongCat, Meituan.}%
          }%
        }%
      }%
    }%
    \par\vspace{2pt}%
    \setcounter{figure}{0}%
    \refstepcounter{figure}%
    \label{fig:teaser}%
    \parbox{1.0\textwidth}{\footnotesize Fig.~\thefigure.~\christmasparty\textbf{.} Through our sparse whole-body control interface and agentic harness, frontier agents modularly plan, compile, and verify sparse keypoint trajectories and five-finger synergies for individual humanoids and heterogeneous humanoid teams in MuJoCo~4.0. Every behavior executes under rigid-body dynamics and fixed Coulomb friction via frozen 50\,Hz sparse WBCs, without arm or leg IK or sticky grasps.}%
  \end{center}%
  \vspace{-8pt}%
}{}{}
\makeatother

\begin{document}

\title{\beziers\textbf{\textcolor{hlred}{Par}}se\textbf{\textcolor{hlyellow}{T}}\santahato Bod\textbf{\textcolor{hlgreen}{y}}: Automated Loco-Manipulation\\Generation via Agentic Sparse Whole-Body Control}

\author{%
  Chongyang Xu$^{1,2,*}$\quad
  Zipeng Ye$^{2,\dagger}$\quad
  Yuchen Xie$^{2}$\quad
  Ziliang Feng$^{1,\text{\scriptsize\ding{41}}}$\\[3pt]
  {\normalsize $^{1}$Sichuan University\qquad $^{2}$Meituan}%
}

\maketitle

\begin{abstract}
Generating humanoid loco-manipulation traditionally requires high-dimensional control, demonstrations, video priors, or contact-breaking shortcuts like arm inverse kinematics (IK) and sticky grasps. Yet most tasks depend little on internal joint posture and succeed whenever six semantic keypoints (two hands, pelvis, torso orientation, and two feet) follow feasible 3D curves with articulated five-finger contact. Exploiting this structure, we present SparseToBody, an agentic sparse whole-body control (WBC) harness in MuJoCo~4.0 that delegates bipedal balance to frozen 50\,Hz sparse WBCs post-trained for stable end-effector editing, eliminating arm and leg IK. Given a 3D scene, a frontier multimodal agent plans embodiment-agnostic keypoint curves ($\mathbf{p}(t)\in\mathbb{R}^3$, $\mathbf{R}(t)\in\mathrm{SO}(3)$) and five-finger synergies in a concise domain-specific language (DSL), which a deterministic compiler adapts across four heterogeneous humanoids into $C^2$ Lie-group trajectories via forward-kinematics (FK) and posture resolution. Under fixed Coulomb friction without sticky welds, agent-synthesized physics rules verify contact and balance and trigger two-level iterative repair upon violations. Across 22 showcase tasks spanning six capability tiers, SparseToBody scales modularly from single-robot mobile and dexterous manipulation (52/52 across four humanoids) to dual-humanoid exchange and concurrent multi-robot teams validated up to 12 humanoids without falls. By decoupling high-level spatial reasoning from embodiment-specific balance, this paradigm scales naturally across new morphologies, arbitrary fleet sizes, and stronger future foundation models.
\end{abstract}

\IEEEpeerreviewmaketitle

\section{Introduction}
\label{sec:intro}

Generating humanoid loco-manipulation behaviors has long been bottlenecked by high-dimensional floating-base control under bipedal balance. Recent neural whole-body controllers have rapidly broken this barrier, scaling general motion tracking from BeyondMimic~\cite{liao2025beyondmimic} and SONIC~\cite{luo2025sonic} to single-GPU SuperMimic~\cite{liao2026supermimic}, and compressing control inputs into sparse-keypoint interfaces~\cite{yang2026sphlm,grit2026deploy,roboparty2026partymimic}. Once whole-body control reduces to a small set of sparse keypoints, each carrying clear physical semantics (hands for manipulation, pelvis and torso for posture, and feet for locomotion), planning collapses from coordinating 29 coupled joints into spatial curve specification.

In parallel, frontier multimodal agents~\cite{gemini2025report,meituan2026longcat25} show strong 3D spatial reasoning and programmatic authoring, already driving fixed-base arms zero-shot via six-degree-of-freedom (6-DoF) Robot-Use Agent (RUA) harnesses~\cite{chu2026openrua,yuan2026ruaharness}. Yet no equivalent harness connects them to floating-base five-finger humanoids. Current humanoid behavior generation instead depends on morphology-bound virtual-reality (VR) teleoperation~\cite{wang2026locomanilab,symbiosis2026humano}, human motion retargeting~\cite{yang2025omniretarget,xu2026humanverse,xu2026lambda0}, video-guided synthesis with static endpoint shifts ($x^\star - e$)~\cite{zhang2026robohome,ren2026atlas}, or sticky grasps and arm IK overrides that compromise contact fidelity and bipedal stability~\cite{wei2026simple,zhang2026robohome}.

Bridging frontier agents directly to sparse whole-body control raises three coupled challenges. Task-level $\mathrm{SE}(3)$ curves authored in object coordinates cannot execute directly across heterogeneous humanoids that span a $1.42\times$ height ratio and differ in arm reach, waist actuation, five-finger hand geometry, and ankle kinematics. Piecewise waypoints or arm-IK overrides violate the $C^2$ velocity, angular-rate, and momentum envelope expected by frozen 50\,Hz neural WBCs, causing falls under contact. Moreover, under real Coulomb friction and multi-robot physical coupling, open-loop curves accumulate horizontal walking drift, slip, and tipping, requiring automated physical verification and iterative repair without invoking a foundation model at every 50\,Hz control step.

\begin{figure*}[t]
\centering
\vspace{-11pt}
\includegraphics[width=1.0\textwidth, trim=0 0 36 60, clip]{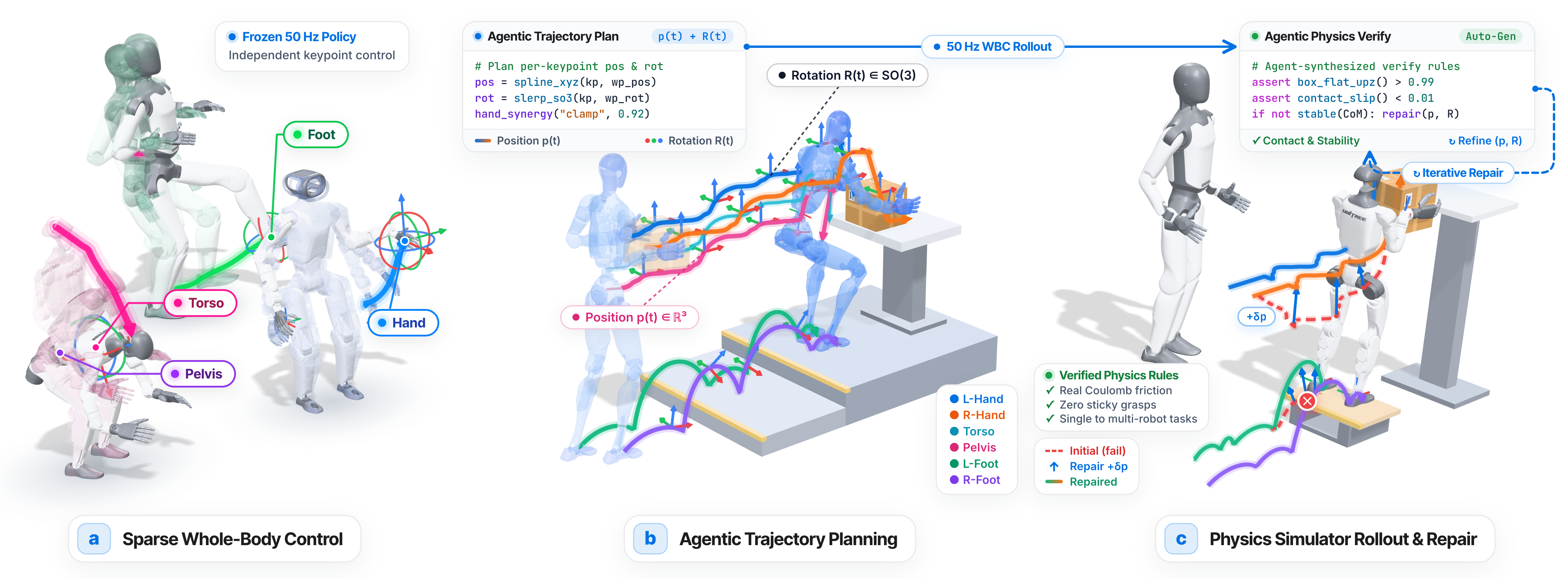}
\vspace{-4pt}
\caption{\textbf{SparseToBody Pipeline.} Building on (a)~a frozen 50\,Hz sparse whole-body controller allowing each of the six limb, pelvis, and torso keypoints to be adjusted independently without arm or leg IK, (b)~a frontier agent plans per-keypoint trajectories $\mathbf{p}(t)\!\in\!\mathbb{R}^3$, $\mathbf{R}(t)\!\in\!\mathrm{SO}(3)$ and five-finger synergies, closing the loop through (c)~fixed-Coulomb MuJoCo~4.0 rollouts where agent-synthesized rules verify stability and trigger iterative repair.}
\label{fig:pipeline}
\vspace{2pt}
\end{figure*}

Our central insight is that most loco-manipulation skills depend little on internal posture, succeeding whenever six sparse keypoints (two hands, torso, pelvis, and two feet) achieve dexterous five-finger contact in 3D space. We introduce \mbox{\beziers\textbf{\textcolor{hlred}{Par}}se\textbf{\textcolor{hlyellow}{T}}oBod\textbf{\textcolor{hlgreen}{y}}} (pronounced \emph{S-Party}, from \emph{ChristmaS-Party} in Fig.~\ref{fig:teaser}), an agentic sparse whole-body control harness in MuJoCo~4.0 spanning four five-finger humanoids (Table~\ref{tab:robots}). Mirroring Fig.~\ref{fig:pipeline}, SparseToBody closes a three-stage loop uniting frozen 50\,Hz sparse whole-body control without arm or leg IK, agentic trajectory planning with deterministic cross-morphology compilation, and real-friction rollouts governed by agent-synthesized rules and two-level repair. Because this decoupled paradigm separates semantic curve planning from low-level balance, it scales cleanly across new humanoid morphologies, arbitrary fleet sizes, and continually improving foundation models. Overall, we summarize our main contributions as follows:
\begin{enumerate}
    \setlength{\itemsep}{0.15pt}
    \setlength{\parskip}{0pt}
    \item We formulate humanoid loco-manipulation generation as agentic curve planning over a frozen sparse-keypoint control interface, decoupling task-level 3D reasoning from floating-base balance without demonstrations, video priors, or arm and leg IK.
    \item We introduce a deterministic cross-morphology compiler and two-level physics repair loop that map one embodiment-agnostic plan into dynamically consistent $C^2$ trajectories across heterogeneous five-finger humanoids under Coulomb friction.
    \item We empirically validate modular generalization across six capability tiers in MuJoCo~4.0, scaling from single-robot mobile and dexterous skills to concurrent teams under real friction without falls.
\end{enumerate}

Building on these validated capabilities, Sec.~\ref{sec:stage2} outlines our Stage-2 plan for single-robot synthetic data generation to train reactive vision-language-action (VLA) policies and exploratory real-to-sim-to-real deployment.

\section{Related Work}
\label{sec:related}

\parahead{Robot-Use Agents and Loco-Manipulation Generation}Fixed-base RUA harnesses~\cite{chu2026openrua,yuan2026ruaharness}, large language model (LLM) tabletop generators~\cite{jing2025humanoidgen}, and demo multipliers~\cite{mandlekar2023mimicgen,jiang2025dexmimicgen,xue2025demogen,chen2026robotwin2} expose 6-DoF end-effector APIs on stationary arms without bipedal balance. On humanoids, prior pipelines retarget human motion capture (MoCap) or egocentric demonstrations~\cite{yang2025omniretarget,xu2026humanverse,xu2026lambda0}, expand seed demonstrations~\cite{lin2026humanoidmimicgen}, rely on VR teleoperation or decoupled simulators~\cite{wei2026simple,wang2026locomanilab,symbiosis2026humano}, or anchor vision-language models (VLMs) to video priors with static endpoint shifts ($x^\star - e$)~\cite{ren2026atlas,zhang2026robohome}. SparseToBody removes human demonstrations, video priors, IK overrides, and sticky grasps, unifying single-robot control and multi-robot planning across four five-finger platforms (Table~\ref{tab:engine_cmp}).

\parahead{Neural Whole-Body and Sparse-Keypoint Control}Whole-body trackers~\cite{he2024omnih2o,he2025hover,ji2024exbody2,ze2025twist,liao2025beyondmimic,luo2025sonic,liao2026supermimic} and sparse-keypoint controllers~\cite{yang2026sphlm,grit2026deploy,roboparty2026partymimic} provide robust 50\,Hz bipedal stabilization. SparseToBody builds directly on frozen sparse WBCs, turning low-level tracking into an agentic trajectory planning and physics-repair harness in MuJoCo~4.0 compatible with existing 3D scene suites and humanoid benchmarks~\cite{li2022behavior1k,nasiriany2024robocasa,wang2024grutopia,jin2025artvip,kim2026molmospaces,sferrazza2024humanoidbench}.

\begin{table}[t]
\centering
\caption{Comparison of SparseToBody with Robot-Use Agents and humanoid generation systems (\cmark{} full, \pmark{} partial, \xmark{} absent).}
\label{tab:engine_cmp}
\setlength{\tabcolsep}{2.2pt}
\resizebox{\columnwidth}{!}{%
\begin{tabular}{lcccccc}
\toprule
System / Harness & Full-Body & Zero Demo/Vid. & Cross-Morph. & 5-Finger / Team & Physics Repair & Real Friction \\
\midrule
MimicGen / DexMG~\cite{mandlekar2023mimicgen,jiang2025dexmimicgen} & \xmark & \xmark & \xmark & \pmark & \xmark & \cmark \\
RoboTwin~2.0~\cite{chen2026robotwin2} & \xmark & \cmark & \cmark & \xmark & \xmark & \pmark \\
OpenRUA / RUA Harness~\cite{chu2026openrua,yuan2026ruaharness} & \pmark & \cmark & \pmark & \xmark & \xmark & \cmark \\
OmniRetarget / $\lambda_0$~\cite{yang2025omniretarget,xu2026lambda0} & \cmark & \xmark & \pmark & \pmark & \xmark & \cmark \\
HumanoidMimicGen~\cite{lin2026humanoidmimicgen} & \cmark & \xmark & \xmark & \xmark & \xmark & \pmark \\
ATLAS~\cite{ren2026atlas} & \cmark & \xmark & \xmark & \xmark & \pmark & \cmark \\
SIMPLE / HUMANO~\cite{wei2026simple,symbiosis2026humano} & \cmark & \xmark & \xmark & \pmark & \xmark & \pmark \\
RoboHome~\cite{zhang2026robohome} & \cmark & \pmark & \pmark & \xmark & \pmark & \pmark \\
\midrule
\textbf{SparseToBody (Ours)} & \cmark & \cmark & \cmark & \cmark & \cmark & \cmark \\
\bottomrule
\end{tabular}%
}
\vspace{-4pt}
\end{table}

\section{Method}
\label{sec:method}

Given a 3D scene $\mathcal{G}$, task goal $g$, and an arbitrary fleet $\mathcal{R}_N$ ($N \ge 1$) of humanoids behind frozen 50\,Hz sparse WBCs $\{\pi_{\text{wbc}}^{(r)}\}$, SparseToBody generates physically verified loco-manipulation trajectories under fixed Coulomb friction. Following Fig.~\ref{fig:pipeline} and Algorithm~1, it closes a three-stage loop uniting (a) a sparse whole-body interface, (b) agentic planning with cross-morphology compilation, and (c) physics rollout with agent-synthesized rules and two-level repair.

\subsection{Sparse Whole-Body Control Interface (Fig.~\ref{fig:pipeline}a)}
\label{sec:wbc_interface}
Controlling 28 to 29 floating-base joints directly under bipedal balance is intractable for foundation-model authoring, whereas adding joint-space arm IK overrides on top of a neural WBC conflicts with its tracking objective and destabilizes balance under load. SparseToBody therefore operates strictly through a frozen 50\,Hz DeploySparse5 policy~\cite{roboparty2026partymimic} per embodiment (Table~\ref{tab:robots}) without arm or leg IK overrides. At each 50\,Hz control step, the unified interface accepts six sparse keypoints and articulated five-finger commands,
\begin{equation}
\label{eq:interface}
\begin{aligned}
    \mathbf{u}_t^{(r)} = \bigl(&\mathbf{T}^{\text{pelvis}}_t,\, \mathbf{R}^{\text{torso}}_t,\, \mathbf{T}^{\text{lwrist}}_t,\, \mathbf{T}^{\text{rwrist}}_t, \\
    &\mathbf{T}^{\text{lankle}}_t,\, \mathbf{T}^{\text{rankle}}_t,\, \mathbf{q}^{\text{hand}}_t\bigr),
\end{aligned}
\end{equation}
where each limb and pelvis keypoint specifies a 6-DoF rigid-body pose $(\mathbf{p}_t, \mathbf{R}_t) \in \mathrm{SE}(3)$, $\mathbf{R}^{\text{torso}}_t \in \mathrm{SO}(3)$ commands independent torso orientation, and $\mathbf{q}^{\text{hand}}_t$ drives the articulated five-finger hands. Internally, DeploySparse5 encodes each full-pose keypoint in 9D (3D position plus 6D continuous rotation) and torso orientation in 6D (51D per future frame), preserving intrinsic shove and load recovery.

Sparse trackers pretrained solely on dynamic human MoCap couple end-effector targets to full-body joint priors, causing stance-foot slip, wobble, or balance loss when an agent edits hand or foot poses statically. To stabilize agentic editing without altering the 50\,Hz DeploySparse5 interface, we post-train each robot's world model and policy on real MoCap clips with smooth online 6-DoF keypoint perturbations mixed with synthetic static-hold, crouch, narrow-stance, and single-leg suspension clips. Post-training relaxes dense full-body joint imitation in favor of fine-grained wrist and ankle pose tracking, relaxed horizontal pelvis tolerance for autonomous balance, stance-foot anti-slip penalties, and tracking-gated stillness damping that suppresses jitter once targets are met.

To eliminate open-loop horizontal drift over multi-meter paths without distorting contact geometry, frame $k = 0$ of the 11-step lookahead window ($k \in \{-1, \dots, 9\}$) stays untouched while future frames ($k \ge 1$) receive clipped velocity feedback,
\begin{equation}
\label{eq:drift}
    \hat{\mathbf{p}}_{t+k}^{\text{xy}} = \mathbf{p}_{t+k}^{\text{xy}} + \mathrm{clip}_{\pm v_{\max}}\!\bigl(k_p(\mathbf{p}_t^{\text{ref,xy}} - \mathbf{p}_t^{\text{sim,xy}})\bigr)\,k\Delta t,
\end{equation}
with gain $k_p$, speed bound $v_{\max}$, step $\Delta t = 0.02$\,s, and reference and simulated pelvis positions $\mathbf{p}_t^{\text{ref,xy}}$ and $\mathbf{p}_t^{\text{sim,xy}}$. Physics rollouts and physically based rendering (PBR) run inside one MuJoCo~4.0 engine (500\,Hz implicit integration, fixed elliptic Coulomb friction $\mu = [1.0, 0.005, 0.0001]$ with torsional friction, without sticky welds). For multi-robot tasks ($N \ge 2$), all $N$ compiled policies step synchronously at 50\,Hz in one physics model with isolated per-robot collision groups preventing self-collisions while preserving floor, object, and inter-robot contacts.

\begin{table}[t]
\centering
\caption{Supported five-finger humanoids unified behind one sparse-keypoint interface in MuJoCo~4.0.}
\label{tab:robots}
\setlength{\tabcolsep}{2.1pt}
\resizebox{\columnwidth}{!}{%
\begin{tabular}{llcccccl}
\toprule
Humanoid & 5-Finger Hand & Height / $z_0$ (m) & Reach / Palm & Body & Fingers (Act.+Mim.) & Total & Key Morphology \\
\midrule
Unitree G1 & Inspire & 1.29 / 0.76 & 0.37\,m / 11.5\,cm & 29 & 24 (24+0) & 53 & 3-DoF waist, compact \\
RoboParty RP1 & Leadshine DH116S & 1.36 / 0.78 & 0.45\,m / 13.8\,cm & 28 & 22 (22+0) & 50 & 0 waist-pitch DoF \\
AgiBot A3~Ultra & OmniHand & 1.74 / 1.07 & 0.52\,m / 11.0\,cm & 29 & 32 (20+12) & 61 & Tallest pelvis \& reach \\
Unitree H2 & Unitree Dex5 & 1.83 / 1.01 & 0.47\,m / 10.5\,cm & 29 & 40 (32+8) & 69 & $+16^\circ$ rev.\ shin-ankle \\
\bottomrule
\end{tabular}%
}
\vspace{-4pt}
\end{table}

\subsection{Agentic Trajectory Planning and Compilation (Fig.~\ref{fig:pipeline}b)}
\label{sec:planning}
Upon attaching to the harness, a frontier agent probes the six-keypoint interface and inspects 3D scene geometry in $\mathcal{G}$ (oriented bounding boxes (OBBs), masses, hinge axes, and navigable footprints) to author an embodiment-agnostic PlanSpec in our Skill DSL,
\begin{equation}
\label{eq:planspec}
    \mathcal{T} = \bigl\{(\tau_k,\; \mathcal{W}_k^{\text{obj}},\; \mathbf{h}_k,\; \mathcal{C}_k,\; \psi_k)\bigr\}_{k=1}^{K}.
\end{equation}
Each phase selects a composable sparse-keypoint primitive $\tau_k$ covering $\mathrm{SE}(3)$ manipulation (point-to-point posing, multi-waypoint splines, and articulated arc pulling), whole-body posture and traversal (kneeling, turning, walking, stepping over obstacles, climbing steps, and settling), curved planar navigation, and human motion retrieval over 624 MoCap clips. Waypoints $\mathcal{W}_k^{\text{obj}} \subset \mathrm{SE}(3)$ are anchored in object coordinates with semantic palm orientations (inward, downward, upward, or vertical handle alignment), time-indexed five-finger grasp synergies $\mathbf{h}_k$ (flat-palm bracing, power wrap, pinch, and hook), stance and multi-robot synchronization barriers $\mathcal{C}_k$, and executable physical verification predicates $\psi_k$.

\parahead{Deterministic Cross-Morphology Resolution}To execute one PlanSpec across humanoids spanning a $1.42\times$ height ratio (Table~\ref{tab:robots}), a deterministic compiler resolves four morphology mismatches from each robot's resting forward-kinematics profile $\boldsymbol{\phi}_r$ with standing pelvis height $z_0$. For hand alignment, each target palm pose $(\mathbf{p}_{\text{palm}}, \mathbf{R}_{\text{palm}})$ maps to the tracked wrist via $\mathbf{p}_{\text{wrist}} = \mathbf{p}_{\text{palm}} - \mathbf{R}_{\text{palm}}(\mathbf{d}_r^{\text{palm}} + \mathbb{I}_{\text{gc}}\Delta\mathbf{p}_r^{\text{gc}})$ (with palm offset $\mathbf{d}_r^{\text{palm}}$, grasp-center offset $\Delta\mathbf{p}_r^{\text{gc}}$, and binary grasp indicator $\mathbb{I}_{\text{gc}} \in \{0,1\}$) and clamps spherically inside arm reach $l_r^{\text{arm}}$, enabling verified grasp, wrist roll, and release across all eight hands. For medium-low targets (0.25 to 0.75\,m), an analytical posture solver applies straight-leg hip-hinge pitch ($\theta_{\text{pel}} = 0.86\,\theta_{\text{tor}}$, $\theta_{\text{tor}} \le 58^\circ$, compatible with RP1's zero waist-pitch DoF) before minimal knee flexion ($\le 0.28\,z_0$), while floor pickups ($\le 0.20$\,m) invoke split-stance kneeling keeping $z_{\text{pel}} \ge 0.41\,z_0$ and pitch $\le 34^\circ$ safely within WBC balance limits. For foot clearance, FK toe lengths align stance feet behind pedals and risers, and detecting resting ankle pitch $|\theta_{\text{rest}}| > 8^\circ$ on Unitree~H2 (where the ankle-roll link sits above the ankle-pitch joint at $+16^\circ$ resting pitch, locking negative toe-up commands near 7\,cm lift) injects positive shin-flexion pitch, achieving 27 to 31\,cm of step clearance. Finally, ray-OBB checks test hand and foot segments against obstacles and insert vertical or lateral clearance knots before spline fitting.

\parahead{Continuous $C^2$ Lie-Group Trajectory Synthesis}Because discontinuous commands destabilize neural WBCs, each keypoint fits a clamped $C^2$ cubic B-spline $\mathbf{p}(t) \in \mathbb{R}^3$ and a Kim--Kim--Shin cumulative B-spline on $\mathrm{SO}(3)$,
\begin{equation}
\label{eq:so3spline}
    \mathbf{R}(t) = \mathbf{R}_0 \prod_{i=1}^{m} \exp\!\bigl(\tilde{B}_i(t)\,\boldsymbol{\Omega}_i\bigr),
\end{equation}
where $\tilde{B}_i(t)$ are cumulative cubic B-spline basis functions, $\mathbf{R}_0$ is the initial orientation, and $\boldsymbol{\Omega}_i \in \mathfrak{so}(3)$ are unconstrained Lie-algebra tangents (clamped with $\boldsymbol{\Omega}_1 = \boldsymbol{\Omega}_{m+2} = \mathbf{0}$) solved via analytical $\mathrm{SO}(3)$ Left-Jacobian Newton iteration ($<10^{-13}$\,rad within five iterations, eliminating $180^\circ$ flips). Analytical derivatives $(\mathbf{v}, \boldsymbol{\omega})$ rescale span durations uniformly to satisfy calibrated WBC speed limits ($\|\mathbf{v}_{\text{pel}}\| \le 0.65$, $\|\mathbf{v}_{\text{wrist}}\| \le 1.15$, $\|\mathbf{v}_{\text{foot}}\| \le 0.85$\,m/s), while a 0.18\,s anticipatory 2D zero-moment point (ZMP) and center-of-mass (CoM) preview shifts the pelvis over the stance foot during single-leg lifts. For curved obstacle traversal, planar navigation combines 2D A*, visibility shortcutting, and $C^2$ smoothing directly into curved heel-toe footsteps ($+13.6^\circ$ strike, $-9.6^\circ$ toe off), while motion-clip retrieval loops and stitches 624 human clips via spherical linear interpolation (SLERP). For $N$-robot teams, one rigid-formation $\mathrm{SE}(2)$ path projects onto synchronized offset footsteps and height-matched crouched postures supporting pillar slaloms and $90^\circ$ carousel pivots.

\subsection{Physics Rollout, Verification, and Iterative Repair (Fig.~\ref{fig:pipeline}c)}
\label{sec:repair}
Smooth kinematic curves still incur physical residuals under heavy payloads, articulated hinges, and multi-robot contact. Alongside $\mathcal{T}$, the agent automatically synthesizes executable physics verification rules $\psi_k$ over MuJoCo contact and state logs, such as object leveling (upright alignment $> 0.99$), contact slip bounds ($< 0.01$), CoM stability, hinge angles, and non-penetration (Fig.~\ref{fig:pipeline}c).

When a rollout violates any verification assertion, SparseToBody applies two-level iterative trajectory repair (Algorithm~1). In the inner loop ($N_{\text{in}} \le 4$), continuous contact residuals over an active window $t \in [t_0, t_1]$ update a bounded keypoint pose residual $\boldsymbol{\delta}_t$ in reference space via damped proportional-derivative iterative learning control (PD-ILC),
\begin{equation}
\label{eq:pdilc}
\begin{aligned}
    \tilde{\mathbf{u}}_t^{(r)} &= \mathbf{u}_t^{(r)} \oplus \boldsymbol{\delta}_t^{(n)}, \\
    \boldsymbol{\delta}_t^{(n+1)} &= \mathrm{clip}\!\Bigl(\mathcal{F}\bigl[\boldsymbol{\delta}_t^{(n)} + \mathbf{K}\,\mathbf{e}_t^{(n)} + \mathbf{L}\,\dot{\mathbf{e}}_t^{(n)}\bigr],\; -\boldsymbol{\epsilon},\; \boldsymbol{\epsilon}\Bigr),
\end{aligned}
\end{equation}
where $\oplus$ denotes manifold pose composition, $\mathbf{e}_t^{(n)} = \mathbf{p}_t^\star \ominus \mathbf{p}_t^{\text{sim},(n)}$ is the MuJoCo tracking error, $(\mathbf{K}, \mathbf{L})$ are PD gains, $\boldsymbol{\epsilon}$ bounds the residual magnitude, and $\mathcal{F}[\cdot]$ is a zero-phase low-pass filter preserving 50\,Hz $C^2$ smoothness without arm IK. When discrete structural assertions fail (falls, collisions, or missed grasps), the outer agentic loop passes structured physics diagnostics $\mathbf{d}$ (fall status, penetration count, wrist tracking error, contact counts, and failed assertions) together with rendered failure frames back to the planning agent to revise PlanSpec parameters or waypoints and re-compile. Every trajectory must pass an uninterrupted open-loop replay from $t = 0$ satisfying all physical assertions without falls or penetrations before acceptance.

\begin{figure}[t]
\centering
\begin{minipage}{\columnwidth}
\hrule height 0.9pt
\vspace{2pt}
\footnotesize
\textbf{Algorithm 1. SparseToBody Agentic Sparse-WBC Harness}
\vspace{1.5pt}
\hrule
\vspace{2pt}
\textbf{Input.} Scene $\mathcal{G}$, task goal $g$, fleet $\mathcal{R}_N$ ($N \ge 1$), frozen WBCs $\{\pi_{\text{wbc}}^{(r)}\}$.\\
\textbf{Output.} Physically verified 50\,Hz rollouts $\{\tilde{\mathbf{u}}_{1:T}^{(r)}\}_{r \in \mathcal{R}_N}$.
\begin{enumerate}
    \setlength{\itemsep}{0.3pt}
    \setlength{\parskip}{0pt}
    \item Agent probes interface, inspects $\mathcal{G}$, and authors PlanSpec $\mathcal{T}$ (Eq.~\ref{eq:planspec}) with verification rules $\{\psi_k\}$.
    \item \textbf{for} $m = 1 \dots M_{\text{repair}}$ \textbf{do}
    \item \quad \textbf{for each} $r \in \mathcal{R}_N$ \textbf{do} resolve FK hand, posture, ankle, and OBB knots (Sec.~\ref{sec:planning}) and compile $C^2$ streams $\mathbf{u}_{1:T}^{(r)}$ (Eqs.~\ref{eq:interface},~\ref{eq:so3spline}).
    \item \quad Roll out $\{\pi_{\text{wbc}}^{(r)}\}$ synchronously in MuJoCo~4.0 (Eq.~\ref{eq:drift}).
    \item \quad \textbf{if} continuous contact residual \textbf{then} run inner-loop PD-ILC (Eq.~\ref{eq:pdilc}).
    \item \quad Evaluate $\{\psi_k\}$ on uninterrupted open-loop replay from $t=0$.
    \item \quad \textbf{if} all assertions pass \textbf{then return} verified rollouts $\{\tilde{\mathbf{u}}_{1:T}^{(r)}\}$.
    \item \quad Pass diagnostics $\mathbf{d}$ and failure frames to outer repair, updating $\mathcal{T}$.
\end{enumerate}
\vspace{1.5pt}
\hrule height 0.9pt
\end{minipage}
\end{figure}

\section{Preliminary Validation}
\label{sec:exp}

\begin{figure*}[t]
\centering
\includegraphics[width=1.0\textwidth]{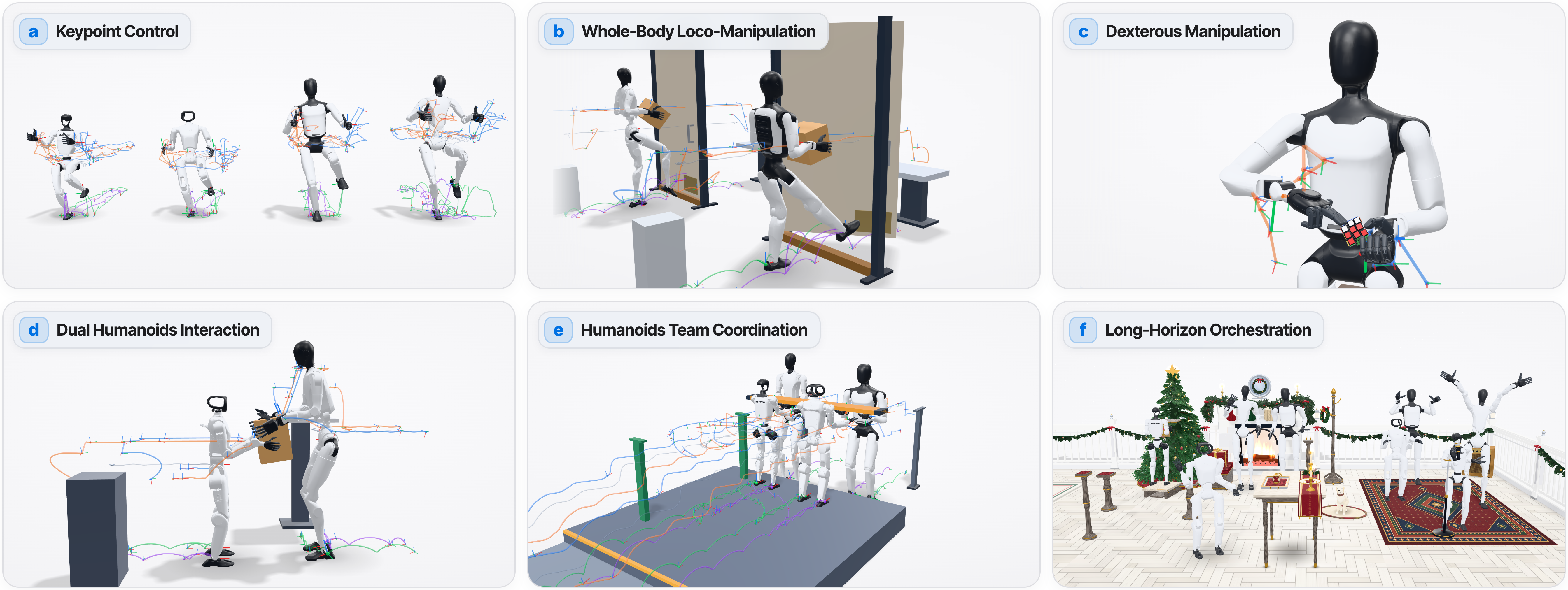}
\caption{\textbf{Six-Capability Validation in MuJoCo~4.0.} Frozen 50\,Hz sparse WBCs run under Coulomb friction without IK or sticky grasps across (a)~Keypoint Control, (b)~Whole-Body Loco-Manipulation, (c)~Dexterous Manipulation, (d)~Dual Interaction, (e)~Team Coordination, and (f)~Long-Horizon Orchestration.}
\label{fig:prelim}
\vspace{2pt}
\end{figure*}

All 22 showcase tasks run in MuJoCo~4.0 under the fixed Coulomb friction of Sec.~\ref{sec:wbc_interface}, using frozen DeploySparse5 WBCs without sticky grasps or arm and leg IK across six tiers (Figs.~\ref{fig:teaser},~\ref{fig:prelim}, Table~\ref{tab:prelim}).

\tierhead{Tier 1}{Keypoint Control}Probing the six-keypoint interface across all four humanoids, the agent exercises five-finger poses, wrist roll, torso bows, $180^\circ$ pivots, $\pm 1.50$\,m strides, and single-leg balance (30.4\,s suite, Table~\ref{tab:prelim}). Tracking holds errors within 0.48 to 2.04\,cm and 0.98 to 5.44$^\circ$ without arm IK, preserving deep squats and shove recovery.

\tierhead{Tier 2}{Whole-Body Loco-Manipulation}Compiling one PlanSpec per skill across all four humanoids achieves 32/32 fall-free completions over eight whole-body tasks (Table~\ref{tab:prelim}). On Can Grasp and Foot-Pedal Bin, FK toe alignment, 0.18\,s ZMP shifting, and grasp-center alignment raise completion from 0/4 to 4/4. On 2-Step 0.24\,m Podium Box Climb, shin-flexion compensation overcomes H2's $+16^\circ$ ankle lock, expanding lift from 7\,cm to 27--31\,cm. Split-stance kneeling handles floor-to-overhead placement, while transferring 4/4 across 1.18\,m door pulling, foot door kicking, heavy crate pushing, and 3.0\,m tray and rack walks.

\tierhead{Tier 3}{Dexterous Manipulation}Pairing sparse balance with five-finger synergies yields 16/16 across four dexterous tasks (52/52 over Tiers~1--3, Table~\ref{tab:prelim}). All four humanoids perform a seated piano recital with sustain pedal, sink a 10-finger golf putt, extract and stack a Layer-3 Jenga block via index-finger poke, and flick a 66-DoF speedcube $+90^\circ$ mid-air with fingertips.

\tierhead{Tier 4}{Dual Humanoids Interaction}With isolated collision groups and phase barriers in one world, four dual scenes succeed fall-free (Table~\ref{tab:prelim}). Beyond a G1 and A3~Ultra greeting combo (handshake, high-five, fist-bump), RP1 slides a box 0.88\,m at 4.3\,m/s ($\mu = 1.0$) into A3~Ultra's $C^2$ catch, hands a box mid-air to H2 for high-shelf placement, and tall A3~Ultra delivers a stool so G1 climbs to a 1.17\,m shelf.

\tierhead{Tier 5}{Humanoids Team Coordination}Projecting one rigid-formation $\mathrm{SE}(2)$ path onto all four humanoids (233 DoFs), Tier~5 validates Giant Table Carry with crouched height matching, 3.4\,m Beam Slalom (2.95 to 6.98\,cm error), Podium Relay and 90$^\circ$ Carousel (40-finger relay and pivot), and a 91.9\,s five-act door, table, and tray round-trip (31,282 contacts, $+94^\circ$ door transit and closure, Table~\ref{tab:prelim}).

\tierhead{Tier 6}{Long-Horizon Orchestration}Composing three four-robot wings in one MuJoCo~4.0 world (12 humanoids, 699 DoFs), a 32.4\,s Christmas House Party coordinates an Entertainment Wing (G1 piano, RP1 and A3~Ultra cooperative Jenga, H2 mid-air Rubik's cube), a Work Wing (tree ornament, wreath, gift, and tray), and a Concert Stage (vocalist and three dancers) with zero falls (4.1 to 15.7\,cm wrist error).

\begin{table}[t]
\centering
\caption{Six-tier validation across 22 tasks in MuJoCo~4.0 with frozen sparse WBCs under fixed Coulomb friction.}
\label{tab:prelim}
\renewcommand{\arraystretch}{0.83}
\setlength{\tabcolsep}{2.0pt}
\resizebox{\columnwidth}{!}{%
\begin{tabular}{llccc}
\toprule
Tier & Capability Showcase & Robots & Horizon & Verified Result (0 Falls) \\
\midrule
\multicolumn{5}{l}{\textit{Single-Robot Control, Loco-Manipulation \& Dexterous Skills (Tiers 1--3, 13 skills $\times$ 4 = 52/52)}} \\
Tier 1 & Full-Body 12-Phase Suite \& Live Control & 4 (each) & 30.4\,s & 0.48--2.04\,cm error, 4/4 pass \\
Tier 2 & Can Grasp \& Foot-Pedal Bin & 4 (each) & 15.1\,s & 0/4 $\to$ 4/4 (WBC ZMP) \\
Tier 2 & Hands-Full Foot Door Kick \& Threshold & 4 (each) & 24.6\,s & 4/4 box carry + foot kick \\
Tier 2 & 1.18\,m Full-Size Door Pull \& Walk & 4 (each) & 27.8\,s & 4/4 arc pull + transit \\
Tier 2 & Single-Knee Kneel to High Shelf & 4 (each) & 13.3\,s & 4/4 floor kneel + overhead \\
Tier 2 & 2-Step 0.24\,m Podium Box Climb & 4 (each) & 20.7\,s & 4/4, H2 lift 27--31\,cm \\
Tier 2 & Heavy Crate Push, Tray \& Rack Walks & 4 (each) & 17.6--20.9\,s & 4/4 across all 3 skills \\
Tier 3 & Seated Concert Piano Recital & 4 (each) & 23.5\,s & 4/4 5-finger keys + pedal \\
Tier 3 & 10-Finger Golf Putting & 4 (each) & 10.2\,s & 4/4 paddle grip + cup putt \\
Tier 3 & Single-Finger Jenga Extract \& Stack & 4 (each) & 39.2\,s & 4/4 index poke + L6 stack \\
Tier 3 & Mid-Air Rubik's Cube Fingertip Solve & 4 (each) & 7.6\,s & 4/4 66-DoF 1-hand flick \\
\midrule
\multicolumn{5}{l}{\textit{Shared-World Dual, 4-Robot (233 DoF), and 12-Robot (699 DoF) Orchestration (Tiers 4--6)}} \\
Tier 4 & Social Greeting Combo (3 Acts) & G1$\times$A3U & 16.5\,s & 1,269 contacts, 3 gestures \\
Tier 4 & High-Impulse Table-Slide Pass ($\mu{=}1.0$) & RP1$\to$A3U & 7.3\,s & 607 contacts, 4.3\,m/s, 0.88\,m \\
Tier 4 & Mid-Air 20-Finger Handover & RP1$\to$H2 & 24.3\,s & 10,933 contacts, high-shelf \\
Tier 4 & Step-Stool Assist \& Climb & A3U$\to$G1 & 29.9\,s & 6,357 contacts, 1.17\,m shelf \\
Tier 5 & 4-Robot Giant Table Carry & All 4 (233 DoF) & 19.6\,s & 5,402 contacts, height match \\
Tier 5 & 3.4\,m Beam S-Curve Slalom & All 4 (233 DoF) & 30.4\,s & 10,546 contacts, 2.95--6.98\,cm \\
Tier 5 & Podium Relay \& 90$^\circ$ Carousel & All 4 (233 DoF) & 41.3\,s & 14,712 contacts, 40-finger relay \\
Tier 5 & 5-Act Door, Table \& Tray Round-Trip & All 4 (233 DoF) & 91.9\,s & 31,282 contacts, $+94^\circ$ door \\
Tier 6 & 12-Humanoid Christmas House Party & 3$\times$4 (699 DoF) & 32.4\,s & 12 robots, 3 wings, 0 falls \\
\bottomrule
\end{tabular}%
}
\vspace{-4pt}
\end{table}

\section{Stage-2 Evaluation Plan}
\label{sec:stage2}

In Stage~2, we test two hypotheses on reactive VLA learning in simulation and exploratory real-world deployment.

\tierhead{H1}{Single-Robot Synthesis and VLA Distillation}We hypothesize that deliberative agentic plans can be distilled into reactive visuomotor and VLA policies executing single-robot tasks directly from vision without a test-time planner, outperforming joint-space targets and open-loop replay under layout randomization. On selected single-robot tasks from Tiers~1 to~3, we will synthesize physically verified five-finger rollouts across randomized poses and layouts in MuJoCo~4.0 under fixed Coulomb friction. We will train ACT~\cite{zhao2023act}, Diffusion Policy~\cite{chi2023diffusionpolicy}, and open VLAs ($\pi_{0.5}$~\cite{intelligence2025pi05}, GR00T~N1~\cite{bjorck2025gr00t}) to predict sparse-keypoint and hand commands directly, reporting held-out task success, fall rate, sample-efficiency scaling, and failure modes across unseen object poses and scene layouts.

\tierhead{H2}{Real-to-Sim-to-Real Agentic Deployment}We hypothesize that sparse trajectories verified in reconstructed MuJoCo~4.0 scenes transfer to physical humanoids via the frozen 50\,Hz sparse WBC with stable balance. On selected tabletop and mobile tasks, we will reconstruct real workspace geometry into MuJoCo~4.0, plan and verify collision-free trajectories in simulation, and execute them on hardware. We will measure real-world task success, balance stability, and tracking discrepancies from scene reconstruction, contact timing, and payload lag without per-task hardware retuning.

\section{Conclusion}
\label{sec:conclusion}

SparseToBody shows that humanoid loco-manipulation becomes substantially more tractable when floating-base balance is delegated to frozen 50\,Hz sparse WBCs post-trained for stable end-effector editing. Decoupling 3D spatial reasoning from full-body joint control lets frontier multimodal agents author embodiment-agnostic curves and five-finger synergies without demonstrations, video priors, or arm and leg IK, scaling across six tiers from 52/52 single-robot skills to 12 concurrent humanoids without falls. More broadly, this paradigm is inherently extensible. Supporting a new humanoid requires only a resting FK profile and sparse WBC, multi-robot tasks compose arbitrary fleet sizes in one shared physics world, and the harness directly inherits future advances in frontier reasoning models and neural whole-body controllers. This interface offers a practical foundation for scalable humanoid data generation and policy learning.

\parahead{Limitations and Future Work}Several limitations remain. Heavy multi-robot payloads still induce 10 to 17\,cm wrist tracking lag (17.5\,cm on A3~Ultra in the 91.9\,s round-trip and 15.7\,cm in expressive dancing), current scenes assume rigid-body geometry without tactile sensing or deformable objects, and all results so far are evaluated in simulation. In Stage~2 and future work, we will distill single-robot rollouts into reactive VLA policies, explore real-to-sim-to-real deployment on physical humanoids, and extend sparse control toward force-aware impedance, tactile feedback, deformables, and online replanning under disturbances. Together, these advances move agentic sparse control from offline synthesis toward autonomous real-world humanoid operation.

\clearpage
\bibliographystyle{plainnat}
\bibliography{references}

\end{document}